\documentclass[11pt]{article}

\usepackage[margin=1in]{geometry}
\usepackage[T1]{fontenc}
\usepackage{lmodern}
\usepackage{microtype}

\usepackage{graphicx}
\usepackage{booktabs}
\usepackage{tabularx}
\usepackage{amsmath}
\usepackage{amssymb}
\usepackage{soul,xcolor, multirow}
\usepackage{authblk}

\usepackage[numbers,sort&compress]{natbib}
\usepackage[hidelinks]{hyperref}

\title{Multi-Level Ensemble Learning with Large Language Models for Systematic Literature Screening in Non-Alcoholic Fatty Liver Disease: A Bagging and Meta-Learning Framework}

\author[1]{Elmira Ahmadinedamani\footnote{Present Insitution: Department of Industrial and Systems Engineering, University of Miami, Coral Gables, FL, USA}}
\author[2,3]{Zhuqi Miao\thanks{
Corresponding author: zhuqi.miao@okstate.edu}}
\author[4]{Abdulaziz Ahmed}
\author[4]{Ahmed Qasem}
\author[5]{Jason T. Cheng}
\author[6]{Jivan Lamichhane}
\author[7]{Matt Vassar}
\author[8]{Zheng Han}
\author[2,3]{Dursun Delen}
\author[3]{William Paiva}

\affil[1]{School of Industrial Engineering and Management,
Oklahoma State University, Stillwater, OK, USA}

\affil[2]{Department of Management Science and Information
Systems, Spears School of Business, Oklahoma State University,
Stillwater, OK, USA}

\affil[3]{Center for Health Systems Innovation,
Oklahoma State University, Stillwater, OK, USA}

\affil[4]{Department of Health Services Administration,
School of Health Professions,
University of Alabama at Birmingham, Birmingham, AL, USA}

\affil[5]{Division of Transplant Surgery,
Department of Surgery, College of Medicine,
University of Oklahoma Health Sciences Center,
Oklahoma City, OK, USA}

\affil[6]{Department of Medicine,
SUNY Upstate Medical University, Syracuse, NY, USA}

\affil[7]{Department of Psychiatry and Behavioral Sciences,
Oklahoma State University Center for Health Sciences,
Tulsa, OK, USA}

\affil[8]{Biomedical Engineering Program,
Department of Engineering and Physics,
University of Central Oklahoma, Edmond, OK, USA}

\date{}

\usepackage{setspace}
\begin{document}

\maketitle

\begin{abstract}

\noindent\textbf{Background:} Systematic literature screening is labor-intensive. Although large language models (LLMs) show potential for automating screening, ensemble strategies across multiple prompts and LLMs remain underexplored.

\noindent\textbf{Objective:} To develop and evaluate a meta-learning- and bagging-enhanced LLM ensemble (MLBE-LLM) framework for literature screening using non-alcoholic fatty liver disease (NAFLD) as a case study.

\noindent\textbf{Materials and Methods:} A benchmark of 999 records was constructed from a systematic review of serum ferritin and NAFLD, with 20 few-shot examples and 979 evaluation records. Four local LLMs were evaluated using self-verification and multi-prompt bagging. The framework incorporated hierarchical multi-LLM aggregation and eight meta-learning classifiers trained on 32 bag-level predictions and evaluated using nested cross-validation.

\noindent\textbf{Results:} Multi-prompt bagging improved precision, specificity, F1-score, and F2-score across all LLMs, reducing workload by 68.9-77.5\%. Multi-LLM aggregation achieved a recall of 0.950 versus 0.800-0.900 for single-LLM bagging, reducing workload by 58.6\%. Meta-learning improved precision (0.129-0.164), specificity (0.910-0.936), and F2-score (0.333-0.422), but reduced recall (0.550-0.700). AdaBoost achieved the highest F1-score (0.264) and F2-score (0.422), reducing workload by 91.2\%. XGBoost achieved the highest ROC-AUC (0.911).

\noindent\textbf{Conclusions:} Bagging and multi-LLM aggregation enhance screening without additional labeled data. Meta-learning improves precision and specificity without additional LLM inference but requires labeled training data and reduces recall. These findings highlight trade-offs among screening sensitivity, workload reduction, and annotation effort.

\paragraph{Keywords:} Large language models; Systematic reviews; Literature screening; Ensemble learning; Bagging; Meta-learning; Few-shot learning; Non-alcoholic fatty liver disease.
\end{abstract}

\section{Introduction}

Systematic reviews represent a cornerstone of evidence-based medicine,
providing a rigorous framework for identifying, evaluating, and
synthesizing evidence from  published clinical studies to
inform clinical decision-making, healthcare policy, and future
research \citep{gurevitch2018,moher2006}.
Many tasks involved in the systematic review process are repetitive
and labor-intensive, requiring researchers to process large volumes
of textual information \citep{siddaway2019,meline2006,khan2003}.
A notable example is the screening of titles, abstracts, and/or full texts of bibliographic records to determine study eligibility. The process typically involves multiple independent reviewers assessing each record against predefined inclusion and exclusion criteria. Discrepancies are then resolved through
discussion to reach a final eligibility decision. Together, these activities require substantial time and effort from reviewers \citep{valizadeh2022,li2023}.

This substantial manual effort has motivated increasing interest in
AI methods to improve the efficiency of systematic review screening
while maintaining high screening quality. A variety of supervised machine learning
approaches, including support vector machines,
logistic regression, and Naive Bayes, among others, have been developed to perform binary classification of
bibliographic records (inclusion vs. exclusion) based on titles and abstracts,  thereby identifying
potentially eligible studies 
\citep{cohen2006,wallace2012,miwa2014}.
These methods were subsequently incorporated into semi-automated
screening tools, such as Abstrackr, EPPI-Reviewer, and Research Screener,
to prioritize citations and reduce reviewer workload
\citep{wallace2012,tsou2020,chai2021}. More recently, deep learning techniques, including CNNs, RNNs,  BiLSTMs, and transformer-based models such as BERT and PubMedBERT, have been explored for
literature screening \citep{kusa2022,lin2023}.

However, many supervised AI approaches require extensive manual annotation of review-specific training data due to variations in eligibility criteria across systematic reviews, limiting their ability to substantially reduce human effort
\citep{wallace2012,miwa2014,tsou2020,chai2021}.
As a result, large language models (LLMs), which can perform literature
screening with minimal task-specific training by following screening
criteria provided in natural-language prompts, have attracted
considerable attention for streamlining study screening in systematic
reviews and meta-analyses. Early studies demonstrated that GPT-3.5
Turbo could support title and abstract screening as a second reviewer,
though false positives still required human reconciliation
\citep{tran2024}. Subsequent studies explored more sophisticated LLM-assisted screening approaches, including multi-layer strategies combining GPT-3.5 and GPT-4 to improve sensitivity and reduce false-negative exclusions \citep{matsui2024}, as well as API-based workflows using ChatGPT and GPT-4 to automate title and abstract screening of a large volume of records across six clinical reviews \citep{guo2024}. Comparative evaluations have since assessed a wide range of contemporary LLMs for literature
screening, including ChatGPT, PaLM, Llama, Gemini, and Claude,  to name a few \citep{li2024,oami2025}.  More notably, beyond individual models, recent studies have shown that both multi-LLM ensembles and human--LLM ensembles can outperform single LLMs, often
achieving higher sensitivity and precision while reducing screening
workload \citep{sanghera2025}. Nevertheless, the application of advanced ensemble learning techniques, such as bagging and meta-learning, to LLM-based literature screening remains relatively underexplored.

\paragraph{Objective:} To develop and evaluate a meta-learning- and bagging-enhanced LLM ensemble (MLBE-LLM) framework for systematic literature screening and investigate the trade-offs between screening performance, workload reduction, and labeled data requirements.

\section{Materials and Methods}
\subsection{Bibliographic Data Preparation and Experimental Setup} 
We constructed a single-topic literature screening benchmark
based on the systematic review by Wang et al., which examined the association between serum ferritin levels and different stages of non-alcoholic fatty liver disease (NAFLD)~\citep{wang2022ferritin}. The review included original observational studies involving adults with NAFLD, using cross-sectional, case-control, or cohort designs. Studies were eligible regardless of the NAFLD diagnostic method or whether adjustments for confounding factors were performed. Studies were excluded if they were reviews, case reports, conference abstracts, protocols, letters, commentaries, meta-analyses, proceedings, interventional studies, animal or in vitro studies, studies involving pediatric patients or patients with other chronic liver diseases, and studies not examining the specified association. 

Following the search strategy and publication cutoff (before July 2022) of the source review, we searched the same three bibliographic databases, PubMed, EMBASE, and Scopus, without language restrictions and retrieved 3,117 bibliographic records.
The retrieved records were then preprocessed in the following steps: \textit{(1) Formatting:} All records were converted into a standardized format comprising title, abstract, DOI, publication year, journal, authors, and source database. \textit{(2) Missing-title filtering:} Records with missing titles were removed. \textit{(3) Deduplication:} Duplicated records were removed  based on DOI or title–abstract pairs. 
\textit{(4) Keyword-based filtering:} Records were retained only if their titles or abstracts contained at least one NAFLD-related disease keyword and at least one ferritin- or iron-related biomarker keyword. \textit{(5) Labeling:} A record was labeled as INCLUDE if its DOI or title matched a study included in the source systematic review. All remaining records were labeled as EXCLUDE.

To simulate a literature screening scenario with limited labeled data, we selected 20 records, comprising 10 INCLUDE and 10 EXCLUDE records, using class-specific cluster-based representative sampling. TF--IDF representations and K-means clustering were used to select representative records closest to the cluster centroids. Only records with a usable title and an abstract containing at least 200 characters were eligible for few-shot selection. Records with missing or shorter abstracts remained eligible for evaluation. The 20 selected records formed a fixed few-shot example pool shared across all LLM-based screening approaches. The 20 selected records were excluded from the evaluation set to prevent data leakage.

Model performance was evaluated using sensitivity (recall), specificity, precision, balanced accuracy, F1-score, F2-score, area under the receiver operating characteristic curve (ROC-AUC), and workload reduction. Workload reduction was defined as the proportion of records classified as EXCLUDE and therefore not retained for subsequent manual screening.


\subsection{Baseline Models}
Two single-LLM multiple-prompt approaches were evaluated as baselines in this study: (1) a self-verification pipeline involving initial classification followed by verification, and (2) LLM bagging that aggregates predictions across multiple prompts.

\subsubsection{Single-LLM Multiple-Prompt Baselines}\label{sec.llm_baseline}
\paragraph{LLM self-verification:}
The baseline was designed as a two-stage pipeline using the same LLM in two separate sessions. In the first session, the LLM was prompted with the screening criteria 
{expressed in natural language, consistent with those used in the source review,} along with the known-label pool as few-shot examples. The model was then applied to the titles and abstracts of the target records to classify each record as INCLUDE, EXCLUDE, or UNSURE and provide a brief rationale for its prediction. In the second session, the same LLM independently reviewed each target record and verified the prediction and rationale generated in the first session, using the same screening criteria and few-shot examples. The verifier was instructed to critically assess the initial decision rather than automatically agree with it and to revise the classification if necessary. The verifier's output was used as the final prediction. For evaluation purposes, INCLUDE and UNSURE were both treated as positive screening signals, whereas EXCLUDE was treated as the negative class. Importantly, a ''positive'' prediction did not indicate immediate inclusion in the systematic review, but rather identified the record as a candidate for subsequent human review. 

\paragraph{LLM bagging:}
For each LLM, eight sets of predictions (bags) were generated using varying few-shot prompts. Diversity across bags was introduced through three sources: (1) \textit{Few-shot examples:} Each bag contained six INCLUDE and six EXCLUDE examples sampled from the fixed 20-record pool using predefined random seeds. (2) \textit{Prompt cores:} Three prompt variants were used, including a base screening prompt, a permissive prompt, and an evidence-checking prompt. (3) \textit{Input views:} Five input representations were used, including full abstract, abstract head, abstract middle, title-only, and masked-ferritin abstract.

INCLUDE and UNSURE predictions were treated as positive screening signals, whereas EXCLUDE predictions were treated as negative. A record was retained for subsequent human review if at least four of the eight bags produced positive predictions. Tied votes (4--4) were conservatively classified as review-needed and therefore treated as positive.

\paragraph{LLMs evaluated:}Four locally deployable LLMs, Mistral-Small 3.2, Llama 3.1 (8B), Gemma 4 (31B), and Qwen 2.5 (7B), were evaluated in this study. 

\subsection{Proposed MLBE-LLM Framework}
\begin{figure}[htbp]
    \centering
    \includegraphics[
    width=\textwidth,
    trim={0 3cm 0 0},
    clip]{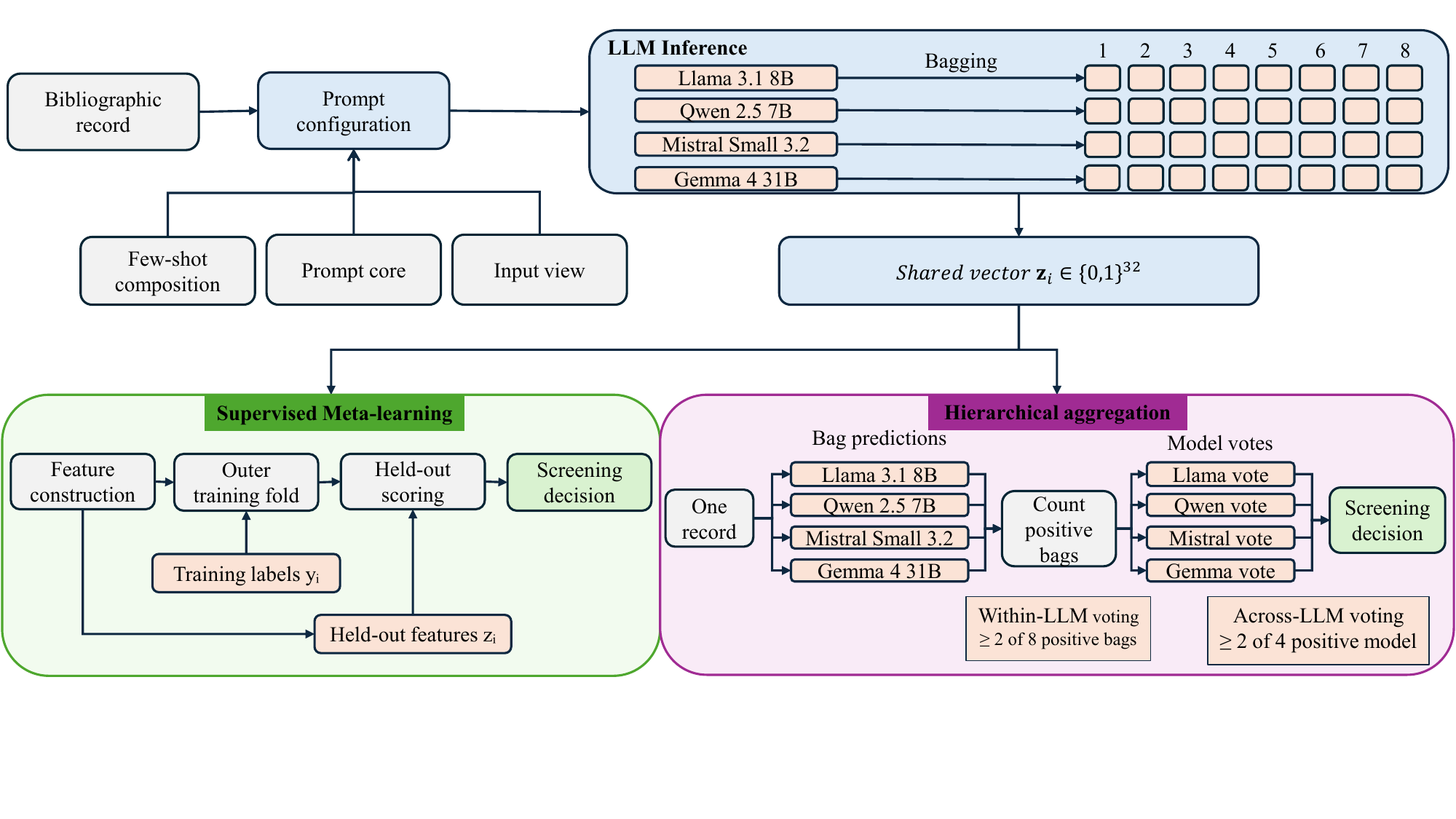}
    \caption{Architecture of the MLBE-LLM framework.
    Four LLMs generate eight bag-level predictions each.
    The resulting binary predictions are used for
    hierarchical aggregation and supervised meta-learning.}
    \label{fig:MLBE-LLM}
\end{figure}

As illustrated in Figure~\ref{fig:MLBE-LLM}, the proposed MLBE-LLM framework integrates hierarchical prediction aggregation and meta-learning to enhance literature screening performance. In Section~\ref{sec.llm_baseline}, bagging was applied to individual LLMs to aggregate predictions across multiple prompts. Building on this approach, we further extended bagging to multiple LLMs to leverage their complementary predictive capabilities. For each record $i$, model $m$, and bag $b$, the screening prediction was encoded as
\begin{equation}
z_{imb} =
\begin{cases}
1, & \text{INCLUDE or UNSURE},\\
0, & \text{EXCLUDE}.
\end{cases}
\end{equation}

Within each LLM, a positive model-level vote was obtained when at least two of its eight bag predictions were positive:
\begin{equation}
v_{im} =
\mathbf{1}\left[
\sum_{b=1}^{8} z_{imb} \geq 2
\right].
\end{equation}

The final hierarchical screening decision was
\begin{equation}
\hat{y}_i^{H} =
\mathbf{1}\left[
\sum_{m=1}^{4} v_{im} \geq 2
\right].
\end{equation}

Here, $\mathbf{1}[\cdot]$ denotes the indicator function. A positive decision indicates retention for human review.

Supervised meta-learning was applied directly to the 32 bag-level predictions. Each record was represented by
\begin{equation}
\mathbf{z}_i =
(z_{i11},\ldots,z_{i48})
\in \{0,1\}^{32}.
\end{equation}

Using reference labels $y_i \in \{0,1\}$, each meta-learner estimated an inclusion score
\begin{equation}
p_i = f_{\theta}(\mathbf{z}_i),
\end{equation}

where $f_{\theta}$ denotes the trained classifier. The learned screening decision was
\begin{equation}
\hat{y}_i^{M} =
\mathbf{1}[p_i \geq \tau],
\end{equation}

where $\tau$ is the classification threshold. The meta-learners used only bag-level predictions as features, without additional LLM inference.

The meta-learning classifiers included class-weighted logistic regression with L1 and L2 regularization, random forest, AdaBoost, gradient boosting, XGBoost, LightGBM, and CatBoost.

Meta-learning performance was evaluated using stratified five-fold outer cross-validation. Within each outer training fold $j$, stratified five-fold inner cross-validation generated out-of-fold probabilities used exclusively for threshold selection.

The threshold was selected by maximizing
\begin{equation}
F_2 = \frac{5PR}{4P+R},
\end{equation}
where $P$ and $R$ denote precision and recall, respectively. Specifically,
\begin{equation}
\tau_j^* =
\arg\max_{\tau \in \mathcal{T}}
F_{2,j}^{\mathrm{inner}}(\tau),
\end{equation}
where $\mathcal{T}$ contains 199 equally spaced thresholds between 0.01 and 0.99. No minimum recall constraint was imposed. Ties were resolved using recall, precision, workload reduction, and then the higher threshold.

The meta-learner was refitted on the complete outer training fold. The selected threshold was applied to the held-out predictions:
\begin{equation}
\hat{y}_i^{M} =
\mathbf{1}[p_i \geq \tau_j^*],
\end{equation}
where $p_i$ is the predicted probability of inclusion for record $i$. Here, $\hat{y}_i^{M}=1$ indicates retention for human review, whereas $\hat{y}_i^{M}=0$ indicates exclusion. Overall performance was calculated from pooled out-of-fold predictions.




\section{Results}

\subsection{Bibliographic Corpus}
\begin{figure}[!t]
\centering
\includegraphics[
    width=\linewidth,
    trim=0 10 0 0,
    clip
]{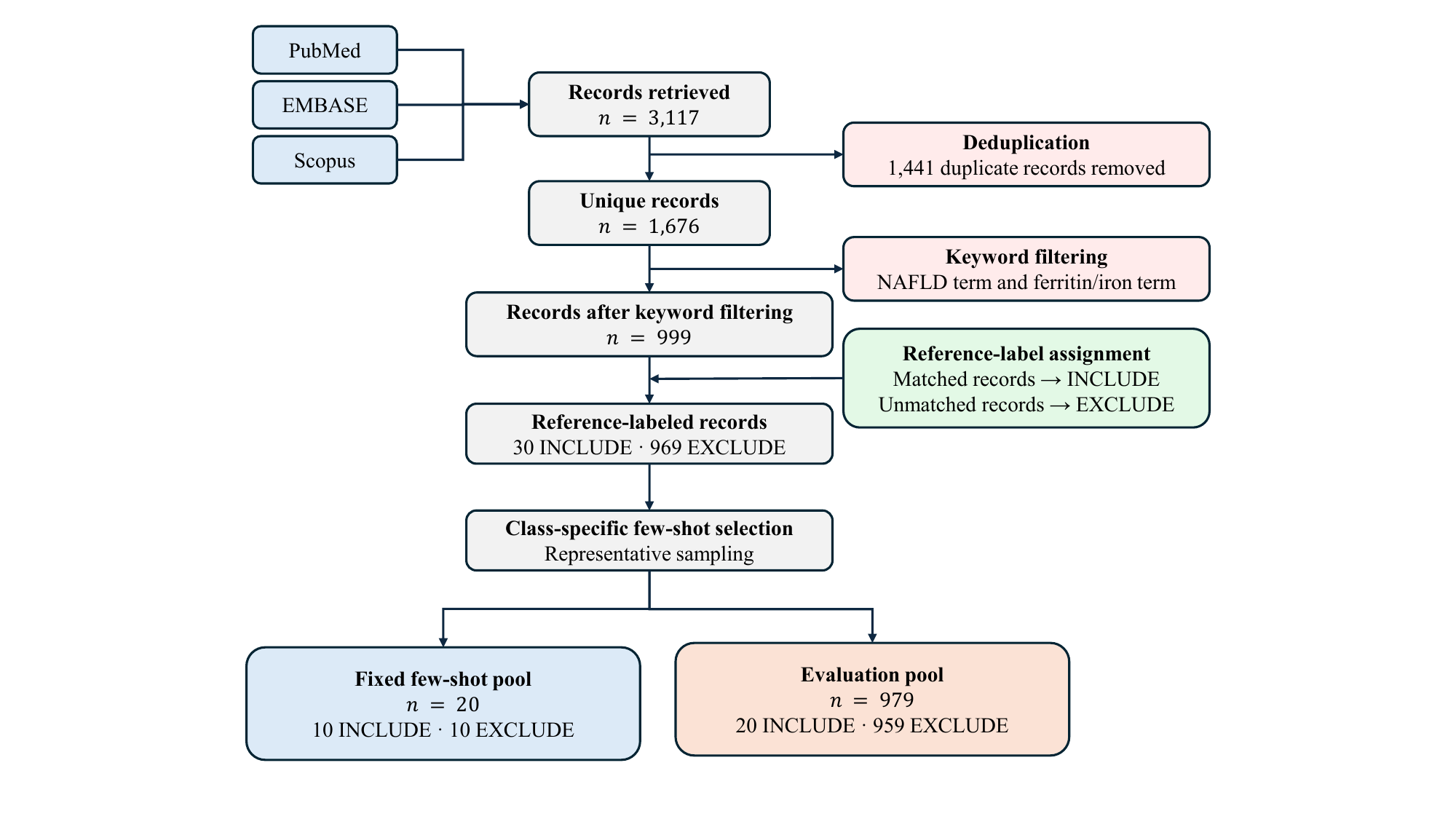}
\caption{Construction of the NAFLD literature-screening benchmark,
including database retrieval, deduplication, keyword filtering,
reference-label assignment, and partitioning into the fixed
few-shot pool and evaluation corpus.}
\label{fig:dataset_flow}
\end{figure}

The overall dataset construction process is summarized in Figure~\ref{fig:dataset_flow}. The initial database search of PubMed, EMBASE, and Scopus retrieved 3,117 records. After removing 1,441 duplicates, 1,676 unique records remained. Domain-specific keyword filtering was then applied to retain records containing at least one NAFLD-related term and at least one ferritin- or iron-related term, resulting in a final dataset of 999 records. Among these, 30 matched studies included in the source systematic review and were labeled INCLUDE, whereas the remaining 969 were labeled EXCLUDE using the reference-matching procedure described in Section~2.1. Two of the 32 studies included in the source review were absent from the original search results. Accordingly, screening performance was evaluated within the retrieved and prefiltered corpus.

Automated screening was performed using titles and available abstracts only, without access to full-text articles. Records with missing or short abstracts were retained. Specifically, 18 records in the final dataset had abstracts shorter than 50 characters, including records with missing abstracts.
After removing the fixed few-shot pool of 20 labeled records (10 INCLUDE and 10 EXCLUDE), the final LLM evaluation set comprised 979 records, including 20 INCLUDE and 959 EXCLUDE records.

\subsection{Literature Screening Performance}

Table~\ref{tab:overall_performance} summarizes the literature screening performance of the single-LLM multiple-prompt baselines and the proposed MLBE-LLM framework. The evaluation dataset comprised 979 bibliographic records, including 20 INCLUDE and 959 EXCLUDE records.

\paragraph{Single-LLM multiple-prompt baselines:}Among the four LLMs evaluated using the self-verification approach, recall ranged from 0.800 to 1.000, specificity from 0.254 to 0.601, and precision from 0.023 to 0.047. Gemma 4 31B achieved the highest recall (1.000), identifying all 20 eligible studies, with 447 false positives. Mistral Small 3.2 achieved the highest specificity (0.601), precision (0.047), F1-score (0.090), and F2-score (0.197) among the self-verification baselines, while maintaining a recall of 0.950. 

Compared with self-verification, single-LLM bagging improved specificity, precision, F1-score, and F2-score across all four LLMs. Specifically, specificity increased from 0.254–0.601 to 0.702–0.787, and precision increased from 0.023–0.047 to 0.059–0.073. The changes in recall varied across models, increasing from 0.850 to 0.900 for Llama 3.1 8B, remaining unchanged at 0.800 for Qwen 2.5 7B, and decreasing from 0.950 to 0.900 for Mistral Small 3.2 and from 1.000 to 0.800 for Gemma 4 31B. Among the single-LLM bagging baselines, Llama 3.1 8B achieved the highest F1-score (0.134), F2-score (0.274), and ROC-AUC (0.901). Llama 3.1 8B achieved a workload reduction of 74.6\%, while retaining 18 of the 20 eligible studies for human review.

\paragraph{Hierarchical multi-LLM aggregation:}The hierarchical aggregation component of the proposed MLBE-LLM framework achieved a recall of 0.950, exceeding that of all four single-LLM bagging baselines (0.800–0.900). It correctly identified 19 of the 20 eligible studies, with one false negative and 386 false positives. Compared with single-LLM bagging, hierarchical aggregation yielded lower specificity (0.597), precision (0.047), F1-score (0.089), and F2-score (0.196). The higher recall was accompanied by a lower workload reduction of 58.6\%, compared with 68.9--77.5\% across the single-LLM bagging baselines.

\paragraph{Supervised meta-learning:}Compared with hierarchical aggregation, all eight meta-learning classifiers achieved higher specificity, precision, F1-scores, and F2-scores, accompanied by lower recall. Across the eight classifiers, specificity ranged from 0.910 to 0.936, precision from 0.129 to 0.164, and recall from 0.550 to 0.700. The number of false positives decreased from 386 under hierarchical aggregation to 61–86 under supervised meta-learning, whereas the number of false negatives increased from one to six–nine.

Among the meta-learning classifiers, AdaBoost achieved the highest recall (0.700), F1-score (0.264), and F2-score (0.422), correctly identifying 14 eligible studies with 72 false positives. AdaBoost achieved a workload reduction of 91.2\%, although six eligible studies were incorrectly excluded. Gradient boosting achieved the highest workload reduction (0.925), specificity (0.936), and precision (0.164), with 12 true positives and 61 false positives. XGBoost achieved the highest ROC-AUC (0.911), followed by LightGBM (0.908) and CatBoost (0.891).

Overall, hierarchical multi-LLM aggregation achieved higher recall than single-LLM bagging, whereas supervised meta-learning achieved higher specificity, precision, F1-scores, and F2-scores than both aggregation approaches. Across the methods reported in Table 1, Gemma 4 31B with self-verification achieved the highest recall, while AdaBoost achieved the highest F1-score and F2-score.

\begin{table*}[t]
\centering
\caption{Performance comparison of LLM self-verification,
single-LLM multi-prompt bagging, hierarchical aggregation,
and supervised meta-learning on the evaluation corpus
($N=979$, including 20 INCLUDE records).}
\label{tab:overall_performance}

\setlength{\tabcolsep}{3.5pt}
\resizebox{\textwidth}{!}{%
\begin{tabular}{l*{12}{r}}
\toprule
& \multicolumn{4}{c}{Confusion matrix}
& \multicolumn{8}{c}{Performance metrics} \\
\cmidrule(lr){2-5}
\cmidrule(lr){6-13}
Method & TP & FP & TN & FN &
WR & Prec. & Rec. & Spec. & BAcc. & F1 & F2 & ROC-AUC \\
\midrule

\multicolumn{13}{l}{\textit{LLM self-verification baseline}} \\
Gemma 4 31B
& 20 & 447 & 512 & 0 & 0.523 & 0.043 & 1.000 & 0.534 & 0.767 & 0.082 & 0.183 & 0.767 \\
Llama 3.1 8B
& 17 & 715 & 244 & 3 & 0.252 & 0.023 & 0.850 & 0.254 & 0.552 & 0.045 & 0.105 & 0.552 \\
Mistral Small 3.2
& 19 & 383 & 576 & 1 & 0.589 & 0.047 & 0.950 & 0.601 & 0.775 & 0.090 & 0.197 & 0.775 \\
Qwen 2.5 7B
& 16 & 484 & 475 & 4 & 0.489 & 0.032 & 0.800 & 0.495 & 0.648 & 0.062 & 0.138 & 0.648 \\

\midrule
\multicolumn{13}{l}{\textit{Single-LLM multi-prompt bagging baseline}} \\
Gemma 4 31B
& 16 & 224 & 735 & 4 & 0.755 & 0.067 & 0.800 & 0.766 & 0.783 & 0.123 & 0.250 & 0.855 \\
Llama 3.1 8B
& 18 & 231 & 728 & 2 & 0.746 & 0.072 & 0.900 & 0.759 & 0.830 & 0.134 & 0.274 & 0.901 \\
Mistral Small 3.2
& 18 & 286 & 673 & 2 & 0.689 & 0.059 & 0.900 & 0.702 & 0.801 & 0.111 & 0.234 & 0.869 \\
Qwen 2.5 7B
& 16 & 204 & 755 & 4 & 0.775 & 0.073 & 0.800 & 0.787 & 0.794 & 0.133 & 0.267 & 0.857 \\

\midrule
\multicolumn{13}{l}{\textit{MLBE-LLM: Hierarchical aggregation}} \\
Hierarchical aggregation
& 19 & 386 & 573 & 1 & 0.586 & 0.047 & 0.950 & 0.597 & 0.774 & 0.089 & 0.196 & 0.865 \\

\midrule
\multicolumn{13}{l}{\textit{MLBE-LLM: Supervised meta-learning}} \\
AdaBoost
& 14 & 72 & 887 & 6 & 0.912 & 0.163 & 0.700 & 0.925 & 0.812 & 0.264 & 0.422 & 0.875 \\
Logistic regression (L2)
& 13 & 73 & 886 & 7 & 0.912 & 0.151 & 0.650 & 0.924 & 0.787 & 0.245 & 0.392 & 0.889 \\
XGBoost
& 13 & 79 & 880 & 7 & 0.906 & 0.141 & 0.650 & 0.918 & 0.784 & 0.232 & 0.378 & 0.911 \\
Logistic regression (L1)
& 13 & 86 & 873 & 7 & 0.899 & 0.131 & 0.650 & 0.910 & 0.780 & 0.218 & 0.363 & 0.884 \\
Gradient boosting
& 12 & 61 & 898 & 8 & 0.925 & 0.164 & 0.600 & 0.936 & 0.768 & 0.258 & 0.392 & 0.876 \\
LightGBM
& 12 & 71 & 888 & 8 & 0.915 & 0.145 & 0.600 & 0.926 & 0.763 & 0.233 & 0.368 & 0.908 \\
CatBoost
& 12 & 79 & 880 & 8 & 0.907 & 0.132 & 0.600 & 0.918 & 0.759 & 0.216 & 0.351 & 0.891 \\
Random forest
& 11 & 74 & 885 & 9 & 0.913 & 0.129 & 0.550 & 0.923 & 0.736 & 0.210 & 0.333 & 0.864 \\

\bottomrule
\end{tabular}%
}

\vspace{3pt}
\begin{minipage}{\textwidth}
\footnotesize
\textit{Note.} TP = true positives; FP = false positives;
TN = true negatives; FN = false negatives;
WR = workload reduction; Prec. = precision;
Rec. = recall; Spec. = specificity;
BAcc. = balanced accuracy.
ROC-AUC was calculated from binary predictions for
self-verification, vote scores for rule-based aggregation,
and predicted probabilities for supervised meta-learning.
Meta-learning results were obtained from pooled outer-fold
predictions.
\end{minipage}
\end{table*}

\section{Discussion}

\subsection{Principal Findings}
In this study, we developed and evaluated a meta-learning- and bagging-enhanced LLM ensemble (MLBE-LLM) framework for systematic literature screening. Unlike existing LLM-based screening approaches that primarily rely on individual LLMs or predefined aggregation rules across a limited number of models, the proposed framework integrates prediction diversity at multiple levels, including few-shot prompt configurations, individual LLMs, and supervised meta-learners. Our findings demonstrate the potential of these ensemble strategies to improve literature screening performance, although different aggregation approaches exhibit distinct trade-offs between identifying eligible studies and reducing manual screening workload.

First, our results demonstrate the benefits of applying bagging to individual LLMs for literature screening. Compared with the self-verification approach, single-LLM bagging consistently improved specificity, precision, F1-score, and F2-score across all four evaluated LLMs. These improvements were achieved without increasing the number of unique labeled examples. Bagging exposes each LLM to different combinations of few-shot examples, prompt cores, and input views, potentially reducing its dependence on any particular prompt configuration. This finding suggests that the predictive capabilities of individual LLMs may not be fully exploited through a single few-shot prompt, even when an additional self-verification step is incorporated. Aggregating predictions across varying few-shot prompts provides an alternative mechanism for mitigating prediction variability associated with example selection. However, the reduction in recall observed for some LLMs indicates that majority voting may also suppress correct positive predictions when eligible studies are recognized by only a minority of prompt configurations.

Second, extending prediction aggregation across multiple LLMs increased recall relative to all four single-LLM bagging baselines. The hierarchical aggregation approach achieved a recall of 0.950, compared with 0.800–0.900 for individual LLMs using bagging. This finding suggests that different LLMs and prompt configurations may possess complementary capabilities in identifying eligible studies. However, the higher recall cannot be attributed solely to model diversity, because hierarchical aggregation also employs a more permissive within-model voting threshold than single-LLM bagging. The use of an inclusion-oriented aggregation rule allows positive screening signals generated by individual ensemble members to be retained, even when other members predict exclusion. This characteristic is particularly relevant to systematic literature screening, where incorrectly excluding an eligible study may have more serious consequences than retaining an irrelevant study for subsequent human review.

Nevertheless, the improvement in recall was accompanied by an increase in false positives and a corresponding reduction in specificity and precision. Moreover, hierarchical aggregation did not outperform the highest-recall self-verification baseline, which identified all eligible studies. These findings indicate that the benefits of multi-LLM ensembles depend not only on the diversity of their constituent models but also on the aggregation mechanism used to reconcile their predictions.

Third, supervised meta-learning provided an alternative approach to combining predictions from multiple LLMs and prompt configurations. All eight evaluated meta-learning classifiers achieved higher precision, specificity, F1-scores, and F2-scores than the hierarchical rule-based aggregation approach. In particular, AdaBoost increased precision from 0.047 to 0.163 and F2-score from 0.196 to 0.422, while reducing the number of false positives from 386 to 72. These results suggest that bag-level predictions contain discriminative information that may not be fully exploited by predefined aggregation rules. Rather than treating all predictions equally, supervised meta-learners can learn the relative predictive contributions of individual ensemble members and, depending on the classifier, potentially capture interactions among their predictions.

An important characteristic of the proposed meta-learning approach is that it operates exclusively on previously generated bag-level predictions, without directly processing the original titles or abstracts or requiring additional LLM inference. Consequently, alternative meta-learning classifiers and decision thresholds can be evaluated using the same set of LLM-generated predictions. This separation between LLM inference and prediction aggregation provides flexibility in adapting the screening framework to different performance objectives while avoiding repeated computationally expensive LLM inference during meta-learner development.

Despite these improvements, the recall of the meta-learning classifiers ranged from 0.550 to 0.700, which may be insufficient for fully automated literature exclusion. Although the classification thresholds were optimized using the F2-score, which assigns greater importance to recall than precision, this objective alone did not ensure sufficiently high sensitivity. The relatively high ROC-AUC values achieved by several meta-learning classifiers suggest that alternative decision thresholds may provide more favorable operating points for recall-oriented screening. Future investigations should therefore consider recall-constrained threshold optimization, in which workload reduction or specificity is maximized subject to a predefined minimum recall requirement. Alternatively, meta-learning predictions could be used to prioritize records for human screening rather than directly exclude records from systematic reviews.

The proposed framework also highlights the importance of considering labeled data requirements when evaluating AI-based literature screening approaches. Both single-LLM bagging and hierarchical multi-LLM aggregation were implemented using the same pool of only 20 labeled examples. Thus, increasing the diversity of prompts and LLMs did not require additional unique labeled examples. In contrast, supervised meta-learning required additional labeled records to learn the aggregation mechanism. Although meta-learning avoids additional LLM inference and direct text-based feature extraction, its supervised training requirements may limit its immediate applicability during the early stages of a systematic review, when only a small number of manually screened records are available.

From a practical perspective, these findings motivate a progressive literature screening workflow. During the initial screening stage, few-shot LLM bagging and hierarchical aggregation could be employed when labeled examples are limited. As additional screening decisions become available through human review, these decisions could subsequently be used to train or update a meta-learner. Such a workflow could combine the limited labeled-data requirements of few-shot LLMs with the adaptive predictive capabilities of supervised ensemble learning. Further investigation is needed to determine the number of labeled records required for meta-learning to achieve reliable screening performance and whether its benefits increase as additional human screening decisions become available.

\subsection{Limitations}
This study has several limitations. First, the proposed framework was evaluated using a single systematic review, limiting the generalizability of the findings. Additionally, reference labels were established by matching records against studies included in the source review rather than through independent manual screening. Future studies should validate the proposed framework across systematic reviews with diverse clinical topics and eligibility criteria. Moreover, the evaluation set contained only 20 eligible records, meaning that a single additional false negative corresponds to a five-percentage-point decrease in recall. Consequently, small differences in screening performance should be interpreted with caution.

Second, only four locally deployable LLMs and a fixed bagging configuration were evaluated. The effects of model selection, ensemble size, and the number and composition of few-shot examples warrant further investigation. Future studies should also investigate the relationship between labeled training sample size and meta-learning performance. The experiments relied on a single fixed few-shot pool and bagging configuration, limiting the assessment of robustness to alternative example selections. The class-specific representative sampling procedure also assumed access to previously labeled candidate records. In prospective screening applications, identifying suitable few-shot examples may require additional annotation effort beyond the 20 examples used for prompting. Furthermore, the evaluated approaches differ in their LLM inference requirements, and their performance was not compared under matched computational budgets.

The supervised meta-learners were trained using a limited number of positive examples relative to the 32-dimensional input representation. Although cross-validation was employed, the small positive sample size may lead to unstable estimates of generalization performance and threshold selection.

Finally, although supervised meta-learning improved precision and specificity, its recall remained insufficient for reliable automated exclusion. Future research should explore recall-constrained threshold optimization and evaluate the computational costs and practical workload reduction of the proposed framework in real-world systematic review workflows.

\section{Conclusion}

This study developed and evaluated a meta-learning- and bagging-enhanced LLM ensemble (MLBE-LLM) framework for systematic literature screening. The results demonstrated that multi-prompt bagging consistently improved precision, specificity, F1-score, and F2-score across individual LLMs without requiring additional labeled examples. Hierarchical multi-LLM aggregation further improved recall relative to single-LLM bagging, while supervised meta-learning improved precision and specificity by learning from complementary predictions across LLMs and prompt configurations without requiring additional LLM inference. However, supervised meta-learning required additional labeled training data and reduced recall to 0.550--0.700, limiting its suitability for automated exclusion of bibliographic records. Overall, the findings highlight the potential of integrating bagging and meta-learning into LLM-based literature screening, while emphasizing the importance of balancing screening sensitivity, workload reduction, and annotation effort. Future research should focus on recall-oriented aggregation strategies and validating the proposed framework across diverse systematic review tasks.


\bibliographystyle{unsrtnat}
\bibliography{references}

@article{gurevitch2018,
  author  = {Gurevitch, Jessica and Koricheva, Julia and
             Nakagawa, Shinichi and Stewart, Gavin},
  title   = {Meta-analysis and the science of research synthesis},
  journal = {Nature},
  year    = {2018},
  volume  = {555},
  number  = {7695},
  pages   = {175--182},
  doi     = {10.1038/nature25753}
}

@article{moher2006,
  author  = {Moher, David and Tsertsvadze, Alexander},
  title   = {Systematic reviews: when is an update an update?},
  journal = {The Lancet},
  year    = {2006},
  volume  = {367},
  number  = {9514},
  pages   = {881--883},
  doi     = {10.1016/S0140-6736(06)68358-X}
}

@article{siddaway2019,
  author  = {Siddaway, Andy P. and Wood, Alex M. and
             Hedges, Larry V.},
  title   = {How to Do a Systematic Review: A Best Practice Guide
             for Conducting and Reporting Narrative Reviews,
             Meta-Analyses, and Meta-Syntheses},
  journal = {Annual Review of Psychology},
  year    = {2019},
  volume  = {70},
  pages   = {747--770},
  doi     = {10.1146/annurev-psych-010418-102803}
}

@article{meline2006,
  author  = {Meline, Timothy},
  title   = {Selecting Studies for Systemic Review:
             Inclusion and Exclusion Criteria},
  journal = {Contemporary Issues in Communication Science and Disorders},
  year    = {2006},
  volume  = {33},
  pages   = {21--27},
  doi     = {10.1044/cicsd_33_S_21}
}

@article{khan2003,
  author  = {Khan, Khalid S. and Kunz, Regina and
             Kleijnen, Jos and Antes, Gerd},
  title   = {Five steps to conducting a systematic review},
  journal = {Journal of the Royal Society of Medicine},
  year    = {2003},
  volume  = {96},
  number  = {3},
  pages   = {118--121},
  doi     = {10.1177/014107680309600304}
}

@article{valizadeh2022,
  author  = {Valizadeh, Amir and Moassefi, Mana and
             Nakhostin-Ansari, Amin and
             Hosseini Asl, Seyed Hossein and
             Saghab Torbati, Mehrnush and Aghajani, Reyhaneh and
             Maleki Ghorbani, Zahra and Faghani, Shahriar},
  title   = {Abstract screening using the automated tool {Rayyan}:
             results of effectiveness in three diagnostic test
             accuracy systematic reviews},
  journal = {BMC Medical Research Methodology},
  year    = {2022},
  volume  = {22},
  pages   = {160},
  doi     = {10.1186/s12874-022-01631-8}
}

@article{li2023,
  author  = {Li, Jimmy and Kabouji, Joudy and Bouhadoun, Sarah and
             Tanveer, Sarah and Filion, Kristian B. and
             Gore, Genevieve and Josephson, Colin Bruce and
             Kwon, Churl-Su and Jette, Nathalie and
             Bauer, Prisca Rachel and Day, Gregory S. and
             Subota, Ann and Roberts, Jodie I. and
             Lukmanji, Sara and Sauro, Khara and
             Alaoui Ismaili, Adnane and Rahmani, Feriel and
             Chelabi, Khadidja and Kerdougli, Yasmine and
             Seulami, Nour Meryem and Soumana, Aminata and
             Khalil, Sarah and Maynard, No{\'e}mie and
             Keezer, Mark Robert},
  title   = {Sensitivity and specificity of alternative screening
             methods for systematic reviews using text mining tools},
  journal = {Journal of Clinical Epidemiology},
  year    = {2023},
  volume  = {162},
  pages   = {72--80},
  doi     = {10.1016/j.jclinepi.2023.07.010}
}

@article{cohen2006,
  author  = {Cohen, A. M. and Hersh, W. R. and
             Peterson, K. and Yen, Po-Yin},
  title   = {Reducing Workload in Systematic Review Preparation
             Using Automated Citation Classification},
  journal = {Journal of the American Medical Informatics Association},
  year    = {2006},
  volume  = {13},
  number  = {2},
  pages   = {206--219},
  doi     = {10.1197/jamia.M1929}
}

@inproceedings{wallace2012,
  author    = {Wallace, Byron C. and Small, Kevin and
               Brodley, Carla E. and Lau, Joseph and
               Trikalinos, Thomas A.},
  title     = {Deploying an Interactive Machine Learning System
               in an Evidence-Based Practice Center: {abstrackr}},
  booktitle = {Proceedings of the 2nd ACM SIGHIT International
               Health Informatics Symposium},
  year      = {2012},
  pages     = {819--824},
  publisher = {Association for Computing Machinery},
  doi       = {10.1145/2110363.2110464}
}

@article{miwa2014,
  author  = {Miwa, Makoto and Thomas, James and
             O'Mara-Eves, Alison and Ananiadou, Sophia},
  title   = {Reducing systematic review workload through
             certainty-based screening},
  journal = {Journal of Biomedical Informatics},
  year    = {2014},
  volume  = {51},
  pages   = {242--253},
  doi     = {10.1016/j.jbi.2014.06.005}
}

@article{tsou2020,
  author  = {Tsou, Amy Y. and Treadwell, Jonathan R. and
             Erinoff, Eileen and Schoelles, Karen},
  title   = {Machine learning for screening prioritization in
             systematic reviews: comparative performance of
             {Abstrackr} and {EPPI-Reviewer}},
  journal = {Systematic Reviews},
  year    = {2020},
  volume  = {9},
  pages   = {73},
  doi     = {10.1186/s13643-020-01324-7}
}

@article{chai2021,
  author  = {Chai, Kevin E. K. and Lines, Robin L. J. and
             Gucciardi, Daniel F. and Ng, Leo},
  title   = {{Research Screener}: a machine learning tool to
             semi-automate abstract screening for systematic reviews},
  journal = {Systematic Reviews},
  year    = {2021},
  volume  = {10},
  pages   = {93},
  doi     = {10.1186/s13643-021-01635-3}
}

@inproceedings{kusa2022,
  author    = {Kusa, Wojciech and Hanbury, Allan and Knoth, Petr},
  title     = {Automation of Citation Screening for Systematic
               Literature Reviews Using Neural Networks:
               A Replicability Study},
  booktitle = {Advances in Information Retrieval:
               44th European Conference on IR Research,
               ECIR 2022, Proceedings, Part I},
  year      = {2022},
  pages     = {584--598},
  publisher = {Springer},
  doi       = {10.1007/978-3-030-99736-6_39}
}

@article{lin2023,
  author  = {Lin, Yucong and Li, Jia and Xiao, Huan and
             Zheng, Lujie and Xiao, Ying and Song, Hong and
             Fan, Jingfan and Xiao, Deqiang and Ai, Danni and
             Fu, Tianyu and Wang, Feifei and Lv, Han and Yang, Jian},
  title   = {Automatic literature screening using the {PAJO}
             deep-learning model for clinical practice guidelines},
  journal = {BMC Medical Informatics and Decision Making},
  year    = {2023},
  volume  = {23},
  pages   = {247},
  doi     = {10.1186/s12911-023-02328-8}
}

@article{tran2024,
  author  = {Tran, Viet-Thi and Gartlehner, Gerald and
             Yaacoub, Sally and Boutron, Isabelle and
             Schwingshackl, Lukas and Stadelmaier, Julia and
             Sommer, Isolde and Alebouyeh, Farzaneh and
             Afach, Sivem and Meerpohl, Joerg and Ravaud, Philippe},
  title   = {Sensitivity and Specificity of Using {GPT-3.5 Turbo}
             Models for Title and Abstract Screening in Systematic
             Reviews and Meta-analyses},
  journal = {Annals of Internal Medicine},
  year    = {2024},
  volume  = {177},
  number  = {6},
  pages   = {791--799},
  doi     = {10.7326/M23-3389}
}

@article{matsui2024,
  author  = {Matsui, Kentaro and Utsumi, Tomohiro and
             Aoki, Yumi and Maruki, Taku and
             Takeshima, Masahiro and Takaesu, Yoshikazu},
  title   = {Human-Comparable Sensitivity of Large Language Models
             in Identifying Eligible Studies Through Title and
             Abstract Screening: 3-Layer Strategy Using {GPT-3.5}
             and {GPT-4} for Systematic Reviews},
  journal = {Journal of Medical Internet Research},
  year    = {2024},
  volume  = {26},
  pages   = {e52758},
  doi     = {10.2196/52758}
}

@article{guo2024,
  author  = {Guo, Eddie and Gupta, Mehul and Deng, Jiawen and
             Park, Ye-Jean and Paget, Michael and Naugler, Christopher},
  title   = {Automated Paper Screening for Clinical Reviews Using
             Large Language Models: Data Analysis Study},
  journal = {Journal of Medical Internet Research},
  year    = {2024},
  volume  = {26},
  pages   = {e48996},
  doi     = {10.2196/48996}
}

@article{li2024,
  author  = {Li, Michael and Sun, Jianping and Tan, Xianming},
  title   = {Evaluating the effectiveness of large language models
             in abstract screening: a comparative analysis},
  journal = {Systematic Reviews},
  year    = {2024},
  volume  = {13},
  pages   = {219},
  doi     = {10.1186/s13643-024-02609-x}
}

@article{oami2025,
  author  = {Oami, Takehiko and Okada, Yohei and Nakada, Taka-aki},
  title   = {Optimal large language models to screen citations
             for systematic reviews},
  journal = {Research Synthesis Methods},
  year    = {2025},
  volume  = {16},
  number  = {6},
  pages   = {859--875},
  doi     = {10.1017/rsm.2025.10014}
}

@article{sanghera2025,
  author  = {Sanghera, Rohan and Thirunavukarasu, Arun James and
             {El Khoury}, Marc and O'Logbon, Jessica and
             Chen, Yuqing and Watt, Archie and Mahmood, Mustafa and
             Butt, Hamid and Nishimura, George and Soltan, Andrew},
  title   = {High-performance automated abstract screening with
             large language model ensembles},
  journal = {Journal of the American Medical Informatics Association},
  year    = {2025},
  volume  = {32},
  number  = {5},
  pages   = {893--904},
  doi     = {10.1093/jamia/ocaf050}
}

@article{wang2022ferritin,
  author  = {Wang, Huanqiu and Sun, Ruyu and Yang, Sisi and
             Ma, Xueqing and Yu, Chengbo},
  title   = {Association between serum ferritin level and the
             various stages of non-alcoholic fatty liver disease:
             A systematic review},
  journal = {Frontiers in Medicine},
  year    = {2022},
  volume  = {9},
  pages   = {934989},
  doi     = {10.3389/fmed.2022.934989}
}

\end{document}